\documentclass[sigconf,nonacm]{acmart}
\renewcommand\footnotetextcopyrightpermission[1]{}

\setcopyright{none}
\usepackage[strings]{underscore}

\usepackage[T1]{fontenc}
\usepackage[utf8]{inputenc}
\usepackage{microtype}
\usepackage{siunitx}
\usepackage{graphicx}
\usepackage{fvextra}

\usepackage{enumitem}
\DeclareUnicodeCharacter{2265}{\geq}
\DeclareUnicodeCharacter{2264}{\leq}
\usepackage{multirow} 
\usepackage[most]{tcolorbox}
\begin{document}

\DefineVerbatimEnvironment{PromptVerbatim}{Verbatim}{
  breaklines,
  breakanywhere,
  fontsize=\footnotesize,
  commandchars=\\\{\}
}

\newtcolorbox{promptbox}{ enhanced, colback=gray!5, colframe=gray!60, boxrule=0.5pt, arc=2pt, left=4pt, right=4pt, top=4pt, bottom=4pt, boxsep=2pt, before={\par\addvspace{6pt}}, after={\par\addvspace{6pt}}, }
\title{Extraction and Standardisation of Vaccine Reactions from Social Media Using Large Language Models}
\thanks{Accepted to the 19th Health Informatics Knowledge Management Conference (HIKM 2026).}
\author{Sedigh Khademi}
\affiliation{%
  \institution{Centre for Health Analytics, Melbourne Children's Campus}
  \streetaddress{50 Flemington Road, Parkville}
  \city{Victoria}
  \country{Australia}
}
\affiliation{%
  \institution{Murdoch Children's Research Institute}
  \streetaddress{50 Flemington Road, Parkville}
  \city{Victoria}
  \country{Australia}
}
\affiliation{%
  \institution{The University of Melbourne}
  \streetaddress{50 Flemington Road, Parkville}
  \city{Victoria}
  \country{Australia}
}

\author{Christopher Palmer}
\affiliation{%
  \institution{Centre for Health Analytics, Melbourne Children's Campus}
  \streetaddress{50 Flemington Road, Parkville}
  \city{Victoria}
  \country{Australia}
}

\author{Muhammad Javed}
\affiliation{%
  \institution{Centre for Health Analytics, Melbourne Children's Campus}
  \streetaddress{50 Flemington Road, Parkville}
  \city{Victoria}
  \country{Australia}
}
\affiliation{%
  \institution{Murdoch Children's Research Institute}
  \streetaddress{50 Flemington Road, Parkville}
  \city{Victoria}
  \country{Australia}
}
\author{Hazel Clothier}
\affiliation{%
  \institution{Centre for Health Analytics, Melbourne Children's Campus}
  \streetaddress{50 Flemington Road, Parkville}
  \city{Victoria}
  \country{Australia}
}
\affiliation{%
  \institution{Murdoch Children's Research Institute}
  \streetaddress{50 Flemington Road, Parkville}
  \city{Victoria}
  \country{Australia}
}
\affiliation{%
  \institution{The University of Melbourne}
  \streetaddress{50 Flemington Road, Parkville}
  \city{Victoria}
  \country{Australia}
}
\affiliation{%
  \institution{Global Vaccine Data Network, University of Auckland}
  \streetaddress{Private Bag 92019, Victoria Street West}
  \city{Auckland}
  \country{New Zealand}
}

\author{Jim Buttery}
\affiliation{%
  \institution{Centre for Health Analytics, Melbourne Children's Campus}
  \streetaddress{50 Flemington Road, Parkville}
  \city{Victoria}
  \country{Australia}
}
\affiliation{%
  \institution{Murdoch Children's Research Institute}
  \streetaddress{50 Flemington Road, Parkville}
  \city{Victoria}
  \country{Australia}
}
\affiliation{%
  \institution{The University of Melbourne}
  \streetaddress{50 Flemington Road, Parkville}
  \city{Victoria}
  \country{Australia}
}
\affiliation{%
  \institution{Global Vaccine Data Network, University of Auckland}
  \streetaddress{Private Bag 92019, Victoria Street West}
  \city{Auckland}
  \country{New Zealand}
}
\affiliation{%
  \institution{Royal Children's Hospital Melbourne}
  \streetaddress{50 Flemington Road, Parkville}
  \city{Victoria}
  \country{Australia}
}
\author{Gerardo Luis Dimaguila}
\affiliation{%
  \institution{Centre for Health Analytics, Melbourne Children's Campus}
  \streetaddress{50 Flemington Road, Parkville}
  \city{Victoria}
  \country{Australia}
}
\affiliation{%
  \institution{Murdoch Children's Research Institute}
  \streetaddress{50 Flemington Road, Parkville}
  \city{Victoria}
  \country{Australia}
}
\affiliation{%
  \institution{The University of Melbourne}
  \streetaddress{50 Flemington Road, Parkville}
  \city{Victoria}
  \country{Australia}
}
\renewcommand{\shortauthors}{Khademi et al.}

\begin{abstract}

Social media offers a complementary source for vaccine safety surveillance, capturing first-person adverse event reports in colloquial language that with the use of natural language processing methods can be mapped to clinical terminologies. We present a pipeline that extracts vaccine adverse event mentions from social media posts and maps them to the Medical Dictionary for Regulatory Activities (MedDRA). Our pipeline initially extracts the verbatim reactions while simultaneously producing normalised clean clinical text versions of the reactions. A second, fixed-logic clinical code-matching stage maps the clinical text to MedDRA Lowest Level Terms (LLTs) by combining exact lexical lookup and embedding-based semantic similarity, with a SNOMED CT fallback. This mapping stage applies identical logic regardless of which upstream model produced the normalised clinical reaction inputs, enabling its use across extractors without retraining.

We compared a frontier commercial model (GPT-5 Nano) and two locally deployable open-weight models (Llama 3.1-8B, Qwen 2.5-7B), against vaccine-related posts from 4 social media platforms, and evaluated the pipeline in two complementary ways.

A \emph{mapping evaluation} measured how accurately the reactions that the models extracted were coded to MedDRA terms. From the 2,123 unique normalised reactions the models produced, we drew a sample of 283 covering each of the matching methods used to find a MedDRA term, from exact lexical matches to low-confidence semantic matches. We sampled more heavily where matching was least confident and weighted the results back to the true proportions. An expert checked each normalised reaction and its assigned MedDRA term against the original post, so the evaluation captured extraction errors as well as mapping errors. Overall accuracy was 79.1\% at the LLT level (strict) and 89.4\% at the level of the parent Preferred Term (PT; lenient). Errors divided almost evenly between extraction (for example, several symptoms merged into one reaction) and mapping; when the extraction was well formed, mapping accuracy reached 94.3\% lenient. Because the matching stage is identical for all inputs, differences by extraction model reflect how readily each model's output could be mapped: accuracy was highest on reactions extracted by GPT-5 Nano (90.5\% strict, 93.0\% lenient), followed by Llama 3.1-8B (76.4\%, 91.2\%) and Qwen 2.5-7B (71.6\%, 83.2\%).

An \emph{end-to-end evaluation} measured what the whole pipeline delivers per post. An expert annotated 380 Reddit posts, recording every qualifying reaction and coding each to a MedDRA PT, to create a reference set of \emph{gold reactions}. All three models were scored against them on the same posts, counting reactions they missed or reported in error as well as those they coded to a different PT. F1 was 0.67 for GPT-5 Nano, 0.56 for Llama 3.1-8B and 0.43 for Qwen 2.5-7B. GPT-5 Nano identified 85\% of the gold reactions, whether or not it coded them correctly,  and the two open-weight models together identified 84\%. GPT-5 Nano and Llama 3.1-8B lost more reactions by coding them to a different PT, or merging them with other reactions, than by missing them, whereas Qwen 2.5-7B lost most by missing them.

Together, the locally deployable open-weight models matched the commercial model's reaction coverage, suggesting an open-weight ensemble as a practical, privacy-preserving alternative to commercial APIs for vaccine safety surveillance, with coding accuracy the main target for improvement.

\end{abstract}



\maketitle

\section{Introduction}
Social media platforms have become a recognised complementary source for pharmacovigilance, capturing first-person accounts of medical experiences that are often under-represented in formal reporting systems \cite{golder2024value,pappa2019harnessing}. When users describe adverse events as they occur and in their own words, these platforms can surface timely, richly contextualised events that complement traditional passive surveillance \cite{buttery2022information,anon2022classifier}. Vaccine safety in particular has been examined through social media, where public discussion of reactions, hesitancy, and safety concerns is extensive~\cite{habibabadi2023australasian,khademi2022vaccine}. Community efforts such as the Social Media Mining for Health (SMM4H) shared tasks have consolidated methods and benchmarks for extracting health information from this informal discourse \cite{klein2025overview}. Our work builds on this established foundation, treating social media as a legitimate signal source and focusing on the downstream challenge of converting its informal content into standardised, clinically usable data.

A substantial line of research addresses the extraction of drug mentions and adverse-event mentions from social media text, progressing from lexicon- and rule-based methods \cite{sarker2015utilizing} to supervised sequence labelling and neural architectures \cite{xu-etal-2024-overview-9th}. These approaches focus primarily on detecting and delimiting reaction mentions within noisy, colloquial text, which is a difficult task given the irregular spelling, abbreviation, and figurative language characteristic of the medium. The identified mentions are then normalised to standardised concepts as a further step.

Extraction and normalisation are typically implemented as separate pipeline stages \cite{magge2021deepademiner}, with normalisation components being trained or tuned against the span distribution and error profile of a single upstream extractor \cite{li-etal-2024-srcb}. In contrast, our pipeline extracts and normalises in one step in response to a chain-of-thought prompt: capturing each reaction in the author's own words and rendering it as a clean, clinically compatible concept drawing on the model's internal biomedical knowledge.

Large language models have been applied to the extraction of clinical information to ground the outputs of models in medical terminologies \cite{agrawal2022large,shah2024ai}. These systems span both large proprietary models accessed through commercial APIs and open, locally-deployable models. For health applications, reliance on commercial APIs raises two practical concerns: the recurring cost of API access at scale, and data governance.  Although our source data is publicly posted social media content rather than clinical records, the same institutional and ethical constraints apply. We compare locally-deployable open models (Llama 3.1 8B, Qwen 2.5 7B) against a frontier API model (GPT-5 Nano) on this task, characterising a cost–accuracy–privacy trade-off relevant to deploying surveillance within a health service. We evaluate mapping quality against a manually labelled reference set, characterising performance across match confidence strata and extraction models, and evaluate end-to-end performance on 380 posts annotated for every qualifying reaction.

Prompt-only extraction approaches have also shown competitive performance with fine-tuned encoders on related social media span-detection tasks in the SMM4H shared tasks, suggesting that carefully designed zero-training prompting strategies can approach the performance of supervised neural models \cite{estuar2026team}. This supports the viability of LLM-based extraction pipelines of the kind evaluated in our work, though span detection alone does not address the additional challenge of downstream normalisation to a controlled clinical vocabulary.

In this paper, we present a pipeline for extracting vaccine adverse events from social media and standardising them to the Medical Dictionary for Regulatory Activities (MedDRA). Our contribution is an explicit lay-to-clinical normalisation stage: rather than mapping colloquial mentions directly to terminology, the pipeline first transforms each reaction into a clean clinical concept (for example, "Hit by a truck" → malaise), which a hybrid matcher then maps to MedDRA through a layered process combining exact lexical lookup, embedding-based retrieval, and a SNOMED CT description as a fallback cue. Each mapping records its provenance, distinguishing exact matches from inferred ones, yielding an auditable concept dictionary that grows as mappings are confirmed.

\section{Data}
\label{sec:data}

Social media data was collected from January 2024 to January 2025 from Reddit, Bluesky, YouTube, and X via each platform's API using targeted keyword sets for Shingles, RSV, and HPV vaccines, resulting in a collection of 88,578 records containing user-generated content discussing these vaccines on multiple social media platforms. Collection and analysis were conducted under ethics approval [HREC 85026].
Data included brand names and variations in their spelling and abbreviations; references to vaccine doses and vaccination status;
discussions of vaccine safety and efficacy; and controversies regarding vaccines.
There were many descriptions of the diseases that vaccines target and experiences of the diseases, and of vaccine reactions - all with their own spelling variations and abbreviations.
Shingles vaccine brand names included Zostavax and Shingrix; RSV data mentioned Arexvy but also included the monoclonal antibodies Nirsevimab and Beyfortus - there were discussions about recent clinical trials and safety regarding these.
HPV data included the vaccines Cervarix and Gardasil.

\section{Method}

We processed the collected social media data using a RoBERTa-based classifier previously developed \cite{anon2022classifier}.
This classifier was trained to identify posts describing personally experienced health issues following vaccination, where "personal" encompassed direct experiences by the post author as well as experiences of family members or individuals personally known to the author.
This initial filtering identified 8,970 records as potentially containing personally experienced health issues following vaccination. From these, a diverse sample of 3,614 records was selected to maximise the variety of reactions represented and to reduce redundancy from near-duplicate posts. Each sampled record was processed independently by three large language models: Llama 3.1 8B, Qwen 2.5 7B, and GPT-5 Nano. An identical prompt and output schema was used, enabling a controlled comparison of the models on the same task.

\subsection{Extraction and validation}

The extraction prompt combined classification and structured extraction in a single chain-of-thought step. The model first determined whether the post described a vaccine reaction personally experienced by the author or a person known to them in the recent past, applying the following criteria: the post must mention a vaccine and a recently experienced reaction; first-person language, diary-style narration, or rhetorical questions implying personal experience were accepted; mild or common reactions qualified if recently and personally described; and posts phrased as questions or containing opinions remained valid provided they clearly reported personal experience. Posts not meeting these criteria were classified as negative and yielded no extracted reactions.
For posts classified as positive, the model extracted each reaction as a separate structured object. Each object captured the vaccine type, dose, the reaction as described, severity, timeline, and affected body part. To support standardisation, the prompt additionally requested two normalised forms of each reaction: a clean clinical concept \textit{NORMALISED\_REACTION} rendering the colloquial description in conventional clinical language, and a candidate \textit{SNOMED_CT} description drawn from the model's internal knowledge. The reaction itself was preserved verbatim in the author's wording, with normalisation deferred to these separate fields. The model was instructed to extract only information explicitly stated, without inference or paraphrase, returning "not mentioned" for unavailable fields, including for the  \textit{normalised\_reaction} if the extracted reaction could not be normalised. The full extraction prompt, including classification criteria and a worked example, is provided in Appendix~\ref{app:prompt}.
To ensure reproducibility, decoding was deterministic (greedy) for all models. A single reaction reported as evolving over time was recorded once with its full time course rather than as multiple reaction records. However, posts reporting reactions to multiple doses or distinct reactions were split into separate records.

\subsection{Mapping to MedDRA}

The normalised reactions were mapped to the Medical Dictionary for Regulatory Activities (MedDRA), the terminology most often used for regulatory adverse-event coding~\cite{brown1999meddra}. We built a reference index of the 80,448 current Lowest Level Terms (LLTs) in the English MedDRA release 28.0, each paired with its parent Preferred Term (PT) so that results could be aggregated at the PT level. Mapping used the \textit{normalised\_reaction} field (the clinical phrase produced during extraction) rather than the verbatim reaction, so that the step was not affected by variation in how posters described their reactions. We refer to each distinct normalised reaction as a \emph{concept}; each concept was mapped once and the result applied to every occurrence.

Each concept was mapped to an LLT in stages. First, an exact match against the LLT index was attempted; exact matches need no further processing. Remaining concepts were mapped by semantic similarity: the concept and the LLT index were embedded with SapBERT~\cite{liu2021self}, a biomedical encoder trained on UMLS synonymy, and the nearest LLT by cosine similarity was selected. Where the normalised reaction did not give a confident match, the SNOMED CT description generated during extraction was matched in the same way, exactly or by semantic similarity. Matches below a similarity threshold, or where the top candidates scored too close together, were flagged for manual review rather than accepted automatically.\footnote{We used a cosine threshold of 0.6 and retained the top three candidates per concept; flagged cases were those below threshold or with a rank-1/rank-2 margin under 0.03.}

Every mapping recorded how it was made. Mappings that were accepted automatically or confirmed on review were added to a concept dictionary, which resolved later occurrences directly and provides a reusable record of social media reaction expressions and their MedDRA codes. The same mapping procedure was applied to the output of all three models, so differences between models in the mapped results reflect differences in what the models extracted, not in how it was mapped.
\subsection{Evaluation}
\label{sec:eval}

We evaluated the pipeline in two complementary ways, each with its own purpose. The \emph{mapping evaluation} is a component test of the extraction and mapping stages. An expert judged a sample of the unique reaction concepts the models extracted, drawn from all four social media platforms and three vaccines (Section~\ref{sec:data}), together with the LLT assigned to each, against its source post. Because the sample is stratified by the matcher's confidence, it shows which kinds of match can be accepted automatically and which need review; because each judgement is made at the LLT, it tests the matcher's most specific output; and its error analysis attributes each failure to the extraction or the mapping stage. It cannot, however, reveal reactions that were never extracted, and its per-model subsets are unequal. 

The \emph{end-to-end evaluation} is a system test. Every qualifying reaction in a set of Reddit posts was annotated, and each model's coded output for those posts was compared with it, so that reactions missed by the classification or extraction steps, and reactions reported in error, are counted as well as miscoded ones. All three models are scored on the same posts, which also gives a balanced per-model comparison. It is scored at the PT level, because several LLTs are often equally valid for a reaction, so agreement with a single gold LLT would understate accuracy.

For the mapping evaluation, we drew a stratified sample of unique normalised concepts for manual labelling, oversampling the harder matching strata where errors are most likely while retaining a minimum of 30 concepts per stratum so that every match type yields a reportable estimate. A domain expert annotator judged each sampled mapping on a three-point scale (correct, partial, wrong), and we report size-weighted accuracy to correct for the stratified sampling design. The same labelled set supports a structured error analysis, categorising incorrect and partial mappings by failure mode to characterise where the pipeline is reliable and where it is not. Full sampling details and judgment criteria are reported alongside the results in Section~\ref{sec:results}.

For the end-to-end evaluation, we annotated at post level 380 Reddit posts: 200 posts sampled at random and 180 posts enriched for less common reactions, selected because at least one model predicted a PT outside the 12 most frequent. Every qualifying reaction in each post was recorded and coded to a MedDRA Lowest Level Term and Preferred Term, following written guidelines: a reaction qualifies if it was experienced by the author or someone personally known to them, is tied to the vaccination by a stated interval or an explicitly stated causal belief, and is reported as having occurred (not negated, hypothetical, figurative, or a symptom of the disease the vaccine prevents). Reactions were coded with MedDRA's vaccine-specific terms (e.g.\ \emph{Vaccination site pain}, \emph{Immunisation reaction}) and, following the MedDRA Term Selection: Points to Consider~\cite{ich2025mtsptc}, a confirmed diagnosis was coded in place of its typical symptoms. Gold annotations were created by reviewing each post in full against the candidate reactions proposed by the three models. Candidates were kept, corrected or discarded, and reactions the models missed were added by the annotator (146 of 780 gold reactions, 18.7\%). We score each model's coded output, every extracted reaction with a mapped PT, against these annotations as precision, recall and F1 over distinct (post, PT) pairs, pooled across posts. A prediction is a \emph{PT match} if its PT equals a gold PT of the same post or one of a small fixed set of accepted equivalents (\emph{Fatigue} and \emph{Malaise}; \emph{Vaccination site pain} or \emph{Injection site pain} and \emph{Pain in extremity}; \emph{Infant irritability} and \emph{Irritability}; \emph{Immunisation reaction} and \emph{Adverse reaction}; \emph{Malaise} and \emph{Illness}; and each \emph{Injection site} PT and its \emph{Vaccination site} counterpart). Under \emph{HLT match}, it may instead share the gold PT's primary High Level Term (HLT). We also report post-level detection, whether a model produced at least one coded reaction for each post containing a gold reaction. Confidence intervals are 95\% percentile bootstrap intervals over posts (2,000 resamples).

To locate where reactions are lost, each model output row on the 380 posts was also linked by hand to the gold reaction or reactions it describes, or to none, regardless of how it was coded. From these links we report, for each model, the share of gold reactions it identified at all; the share of identified reactions whose row was coded to the gold PT or an accepted equivalent; the share of identified reactions that appeared only in rows combining several reactions; and the share of its rows that describe no qualifying reaction. Rows in which a model reported no reaction were excluded.

\subsection{Model comparison}

Because all three models processed the same records with an identical prompt and were standardised through the same matcher, their outputs are directly comparable. We compare the models on extraction yield (reactions identified per positive post) and the overlap of their normalised-reaction vocabularies on a common ground subset of posts on which all three models identified a personal vaccine adverse event. This characterises whether locally deployable open models match the frontier API model on this task and where they diverge.

\section{Results}
\label{sec:results} 
\subsection{Mapping evaluation: sampling}
\label{sec:mapsample}

Because exact lexical matches are correct by construction, evaluating every mapping 
would expend most effort confirming unambiguous cases. We therefore drew a stratified sample from the 2,123 unique normalised reaction concepts produced across all three models' extraction outputs (excluding unpopulated fields), partitioning concepts by the matcher's behaviour into five strata: exact lexical matches; high-confidence 
embedding matches (cosine $\geq 0.80$); low-confidence embedding matches (cosine 
$< 0.80$); matches resolved through the SNOMED CT-description fallback; and cases 
automatically flagged for review. Sampling was weighted toward the embedding and 
review strata, where errors are most likely, while retaining a minimum number from 
each stratum so that every match type yields a reportable estimate. This produced 
283 labelled concepts. A domain expert annotator judged each mapping against 
the reaction and its source post on a three-point scale: \emph{correct} (the 
assigned LLT is accurate), \emph{partial} (the LLT is incorrect but resolves to 
a correct Preferred Term, and is therefore clinically equivalent for surveillance 
aggregation), and \emph{wrong} (incorrect at the LLT and PT levels).

Because the sample over represents the harder strata, we report a size-weighted 
overall accuracy, weighting each stratum's observed accuracy by its true frequency 
among all 2,123 unique reactions, with 95\% Wilson confidence intervals. We report 
two thresholds: a \emph{strict} measure (correct only) and a \emph{lenient} measure 
(correct or partial), reflecting clinical usability where an LLT resolving to the 
correct Preferred Term is fit for aggregation.

\subsection{Mapping accuracy}

Per-stratum accuracy is shown in Table~\ref{tab:strata}. Accuracy tracked the matcher's own confidence: exact lexical matches were reliable (96.0\% strict), high-confidence embedding matches strong (81.1\% strict, 91.1\% lenient), and low-confidence embedding matches markedly weaker (42.9\% strict, 68.6\% lenient), confirming that the confidence signal used for automatic review-flagging is well-calibrated. The two incorrect mappings in the exact-match stratum were both extraction-attributable; conditioning on valid extractions, exact lexical matching was error-free on this sample. Weighting per-stratum accuracy by true stratum frequency, the pipeline achieved an overall 79.1\% strict and 89.4\% lenient accuracy in mapping lay reactions to MedDRA LLTs.

\begin{table}[t]
\centering
\small
\begin{tabular}{lrll}
\toprule
\textbf{Stratum} & \textbf{n} & \textbf{Strict (95\% CI)} & \textbf{Lenient (95\% CI)} \\
\midrule
Lexical (exact)        & 50 & 96.0\% [87--99] & 96.0\% [87--99] \\
SNOMED fallback        & 33 & 87.9\% [73--95] & 93.9\% [80--98] \\
Embedding ($\geq$0.80) & 90 & 81.1\% [72--88] & 91.1\% [83--95] \\
Needs review           & 40 & 67.5\% [52--80] & 85.0\% [71--93] \\
Embedding ($<$0.80)    & 70 & 42.9\% [32--55] & 68.6\% [57--78] \\
\midrule
\textbf{Weighted overall} & 283 & \textbf{79.1\%} & \textbf{89.4\%} \\
\bottomrule
\end{tabular}
\caption{Per-stratum mapping accuracy with 95\% Wilson confidence intervals. Strict = exact LLT; lenient = correct Preferred Term. The overall row is weighted by each stratum's true frequency among all 2,123 unique normalised reaction concepts across all three models' extraction outputs.}
\label{tab:strata}
\end{table}
\subsection{Error analysis}
\label{sec:errors}

We categorised the 76 incorrect or partial mappings by the pipeline stage responsible. An error was attributed to the \emph{extraction} stage when the source post did not support the extracted concept, for example, non-reaction content or several distinct symptoms concatenated into a single concept, meaning the matcher had faithfully mapped a malformed input. It was attributed to the \emph{mapping} stage when a valid reaction was extracted but an incorrect LLT was selected. Genuinely ambiguous cases were assigned to the mapping stage, so as not to understate mapping error.
Under this attribution, errors divided almost evenly between stages: 37 were extraction-attributable and 39 mapping-attributable. The most frequent extraction failures were compound concepts (n=17), where multiple distinct symptoms were merged into one reaction and should have been split; figurative language taken literally (n=7), such as ``hit like a truck'' mapped to a haemorrhage term; vague non-specific phrasing (n=8); and non-reaction content (n=5). On the mapping side, the dominant pattern was right-concept/wrong-granularity (n=22): an LLT that was incorrect but resolved to a correct Preferred Term — clinically equivalent errors that account for the gap between strict and lenient accuracy. A smaller number were genuine semantic mismatches (n=15).
Conditioning on a valid extraction (that is, removing the 37 extraction-attributable failures) the mapping stage alone achieved 84.1\% strict and 94.3\% lenient accuracy on the evaluation sample. This decomposition indicates that the mapping stage is highly reliable when supplied with a well-formed reaction, and that the principal remaining source of error is upstream extraction, particularly the splitting of compound reactions.

\begin{table}[t]
\centering
\small
\begin{tabular}{llr}
\toprule
\textbf{Stage} & \textbf{Category} & \textbf{n} \\
\midrule
\multirow{4}{*}{Extraction}
  & Compound concept            & 17 \\
  & Vague / non-specific        & 8 \\
  & Figurative literalisation   & 7 \\
  & Not a reaction              & 5 \\
\cmidrule(lr){1-3}
\multirow{3}{*}{Mapping}
  & Right PT, wrong LLT         & 22 \\
  & Wrong concept (semantic)    & 15 \\
  & SNOMED CT fallback error    & 2 \\
\midrule
\multicolumn{2}{l}{\textbf{Total}} & \textbf{76} \\
\bottomrule
\end{tabular}
\caption{The 76 incorrect or partial mappings by responsible pipeline stage and failure category. Extraction-attributable: 37; mapping-attributable: 39. Ambiguous cases were assigned to the mapping stage. Conditioning on valid extractions, mapping accuracy was 84.1\% strict / 94.3\% lenient on the evaluation sample.}
\label{tab:errors}
\end{table}

\subsection{Mapping accuracy by extraction model}
\label{sec:permodel}

Table~\ref{tab:model_accuracy} presents weighted mapping accuracy separately for the reactions extracted by each model. Because the matching stage is identical for all inputs, these differences reflect the extraction and normalisation produced by each LLM rather than the matcher itself. Mapping accuracy was highest on reactions extracted by GPT-5 Nano (90.5\% strict), followed by Llama 3.1-8B (76.4\%) and Qwen 2.5-7B (71.6\%). Lenient accuracy was more similar across models (83.2--93.0\%), indicating that all three models generally produced extractions that could be normalised to the correct Preferred Term, with larger differences occurring at the more specific Lowest Level Term (LLT) level.

Performance differences were greatest in the more challenging strata. Among low-confidence embedding matches, strict accuracy was 57.1\% on reactions extracted by GPT-5 Nano, compared with 30.0\% for Llama 3.1-8B and 36.4\% for Qwen 2.5-7B. For cases needing review, it was 90.9\% on GPT-5 Nano's reactions, compared with 66.7\% and 50.0\% for Llama 3.1-8B and Qwen 2.5-7B, respectively. These differences were concentrated in the strata where normalisation was most uncertain, suggesting that GPT-5 Nano generated reaction descriptions that were easier to normalise consistently.

Because the evaluation sample was stratified by match confidence rather than by extraction model, the per-model subsets differed in size (GPT-5 Nano: $n=109$; Llama 3.1-8B: $n=110$; Qwen 2.5-7B: $n=72$) and were not independent, with seven concepts appearing in the outputs of more than one model. Consequently, these per-model comparisons should be interpreted as exploratory rather than definitive. The end-to-end evaluation (Section~\ref{sec:endtoend}) complements this with a comparison on identical posts at the PT level.

\begin{table}[t]
\centering
\small
\begin{tabular}{lrrr}
\toprule

\textbf{Model} & \textbf{n} & \textbf{Strict (weighted)} & \textbf{Lenient (weighted)} \\
\midrule
GPT-5 Nano   & 109 & 90.5\% [82–96] & 93.0\% [85–98] \\
Llama 3.1-8B & 110 & 76.4\% [66–86] & 91.2\% [84–96]\\
Qwen 2.5-7B  &  72 & 71.6\% [58–84] & 83.2\% [70–93]\\
\midrule
\textbf{Overall} & \textbf{283} & \textbf{79.1\%} & \textbf{89.4\%} \\
\bottomrule
\end{tabular}
\caption{Weighted mapping accuracy on the reactions extracted by each model, with 95\% bootstrap confidence intervals (10,000 resamples, stratified by match confidence). Weights correspond to the true frequencies of the confidence strata among all 2,123 unique reactions. The overall row was calculated from all 283 labelled concepts independently of the per-model analyses. Because the model subsets are unequal and partially overlapping, the per-model results should be interpreted cautiously.}
\label{tab:model_accuracy}
\end{table}

The bootstrap confidence intervals (Table~\ref{tab:model_accuracy}) are wide given the modest per-model sample sizes, and the strict-accuracy intervals for Llama 3.1-8B and Qwen 2.5-7B overlap substantially (66--86\% and 58--84\% respectively), indicating that the difference between these two models is not strongly supported by the current evaluation sample. GPT-5 Nano's advantage is comparatively more robust, with limited overlap against both other models.

\subsection{Model comparison on common ground posts}
To enable a  comparison of extraction behaviour, we identified the subset of posts on which all three models independently identified a personal vaccine adverse event, yielding 1,642 common-ground posts (45.4\% of the 3,614 sampled records). On this subset, all three models performed extraction under identical conditions, isolating differences in extraction behaviour from differences in upstream classification.

Table~\ref{tab:extraction} summarises extraction volume and mapping characteristics for each model on the common-ground posts. Llama 3.1-8B extracted the most reactions overall (3,052) and the highest mean per post (1.86), while Qwen 2.5-7B extracted fewer reactions per post (mean 1.52) despite reaching the same number of unique concepts as Llama (565 vs 565). GPT-5 Nano extracted fewer unique concepts (478), but its reactions had the highest mapping accuracy (Table~\ref{tab:model_accuracy}) and it had the highest precision in the end-to-end evaluation (Section~\ref{sec:endtoend}), suggesting its extractions favoured precision over breadth. A higher proportion of Qwen 2.5-7B's reactions were mapped by embedding similarity (41.1\%) than of GPT-5 Nano's (28.8\%) or Llama 3.1-8B's (27.8\%), indicating that Qwen's normalised reactions less often matched a MedDRA term exactly and more often required semantic matching.

\begin{table}[t]
\centering
\small
\setlength{\tabcolsep}{4pt}
\begin{tabular}{lrrr}
\toprule
& \textbf{GPT-5} & \textbf{Llama} & \textbf{Qwen} \\
& \textbf{Nano} & \textbf{3.1-8B} & \textbf{2.5-7B} \\
\midrule
Reactions extracted       & 2,885  & 3,052  & 2,493  \\
Mean reactions per post   & 1.76   & 1.86   & 1.52   \\
Unique concepts           & 478    & 565    & 565    \\
\midrule
Exact match               & 65.4\% & 69.8\% & 55.8\% \\
Embedding match           & 28.8\% & 27.8\% & 41.1\% \\
Exact match via SNOMED CT & 0.6\%  & 0.6\%  & 0.8\%  \\
Not mapped                & 5.2\%  & 1.8\%  & 2.3\%  \\
\bottomrule
\end{tabular}

\caption{Extraction behaviour on the 1,642 common-ground posts on which all three models identified a personal vaccine adverse event. The match rows show how the mapping stage resolved each model's extracted reactions and sum to 100\%. Exact match: string match against the MedDRA LLT index; embedding match: SapBERT semantic similarity; exact match via SNOMED CT: the normalised reaction had no match but the SNOMED CT description generated during extraction matched exactly; not mapped: the model returned no normalised reaction. Unique concepts exclude reactions with no normalised form.}

\label{tab:extraction}

\end{table}
Concept overlap across models was limited: only 111 concepts were extracted by all three models, while the majority (965 of 1,231) were extracted by one model only (Table~\ref{tab:overlap}). GPT-5 Nano shared 45.4\% of its concepts with at least one other model; Llama 3.1-8B shared 42.1\%; and Qwen 2.5-7B shared the fewest (33.3\%), with 377 concepts extracted by Qwen alone. Because concepts are compared as exact strings, part of this divergence reflects different wording of the same reaction rather than different reactions; the end-to-end evaluation (Section~\ref{sec:endtoend}) measures agreement at the level of the reactions themselves.
\begin{table}[t]

\centering

\small

\begin{tabular}{lr}
\toprule
\textbf{Concepts extracted by} & \textbf{Count} \\
\midrule
All three models          & 111 \\
GPT-5 Nano and Llama only & 78  \\
GPT-5 Nano and Qwen only  & 28  \\
Llama and Qwen only       & 49  \\
\midrule
GPT-5 Nano only           & 261 \\
Llama 3.1-8B only         & 327 \\
Qwen 2.5-7B only          & 377 \\
\midrule
\textbf{Total unique}     & \textbf{1,231} \\
\bottomrule
\end{tabular}

\caption{Concept overlap across models on the 1,642 common-ground posts. Concepts are unique normalised reactions; overlap is based on exact string match of the \textit{normalised\_reaction} field.}
\label{tab:overlap}
\end{table}

\subsection{End-to-end evaluation}
\label{sec:endtoend}
\begin{table*}[t]
\centering
\begin{tabular}{lcccccc}
\toprule
\textbf{Model} & \textbf{Precision} & \textbf{Recall} & \textbf{PT-match F1} & \textbf{PT-match F1,} & \textbf{HLT-match F1} & \textbf{Detection F1} \\
 & & & & \textbf{random 200} & & \\
\midrule
GPT-5 Nano   & 0.765 & 0.601 & 0.673 [0.633--0.711] & 0.690 & 0.699 [0.662--0.736] & 0.912 [0.889--0.935] \\
Llama 3.1-8B & 0.607 & 0.514 & 0.557 [0.519--0.593] & 0.544 & 0.603 [0.567--0.638] & 0.897 [0.873--0.920] \\
Qwen 2.5-7B  & 0.681 & 0.313 & 0.429 [0.383--0.473] & 0.530 & 0.447 [0.402--0.489] & 0.754 [0.713--0.792] \\
\bottomrule
\end{tabular}
\caption{End-to-end evaluation on the 380 Reddit posts (327 with at least one gold reaction; 776 gold post--PT pairs). Precision and recall are for PT match: the predicted PT equals a gold PT of the same post or an accepted equivalent. PT-match F1, random 200: the 200 randomly sampled posts alone, excluding the 180 posts enriched for less common reactions. HLT match: the predicted PT may instead share the primary High Level Term of a gold PT of the same post. Detection: identifying posts that contain at least one gold reaction. 95\% bootstrap confidence intervals in brackets.}
\label{tab:endtoend}
\end{table*}

\begin{table*}[t]
\centering
\begin{tabular}{lccccc}
\toprule
\textbf{Model} & \textbf{Identified} & \textbf{Correctly coded,} & \textbf{Identified and} & \textbf{Identified only in} & \textbf{Rows with no} \\
 & & \textbf{of identified} & \textbf{correctly coded} & \textbf{combined rows} & \textbf{gold reaction} \\
\midrule
GPT-5 Nano   & 84.5\% [81.6--87.3] & 71.2\% & 60.2\% & 23.9\% & 9.4\% \\
Llama 3.1-8B & 78.9\% [74.5--82.8] & 65.2\% & 51.4\% & 23.5\% & 16.7\% \\
Qwen 2.5-7B  & 59.7\% [53.9--65.9] & 52.5\% & 31.3\% & 53.6\% & 13.0\% \\
\bottomrule
\end{tabular}
\caption{Reaction-level analysis of the end-to-end evaluation (776 gold reactions in 380 posts), from a manual linking of each model output row to the gold reactions it describes. Identified: the model produced a row describing the reaction, however it was coded (95\% bootstrap confidence interval over posts). Correctly coded: of the identified reactions, those whose row was coded to the gold PT or an accepted equivalent. Identified only in combined rows: identified reactions that appeared only in rows describing several reactions. Rows with no gold reaction: share of the model's rows that describe no qualifying reaction. Shares other than Identified are relative to each model's own output, which differs in size between models.}
\label{tab:links}
\end{table*}

Table~\ref{tab:endtoend} reports the end-to-end evaluation on the 380 test posts. Unlike the mapping evaluation (Sections~\ref{sec:mapsample}--\ref{sec:permodel}), it scores all three models on the same posts and counts reactions that were missed or reported in error. GPT-5 Nano achieved the highest PT-match F1 (0.673), followed by Llama 3.1-8B (0.557) and Qwen 2.5-7B (0.429); the confidence intervals of GPT-5 Nano do not overlap those of Llama 3.1-8B. GPT-5 Nano and Llama 3.1-8B identified nearly all posts containing a gold reaction (detection recall 0.924 for both); the difference between them lies mainly in precision (0.765 and 0.607), consistent with Llama 3.1-8B's broader extraction (Table~\ref{tab:extraction}). Qwen 2.5-7B's low recall (0.313) arises mostly because it failed to identify a personal vaccine adverse event in 117 of the 327 posts containing a gold reaction, and so extracted nothing from them. HLT matching raised F1 only slightly (0.699, 0.603 and 0.447), because the accepted equivalents already credit the most common near-synonymous codings. Because the 180 enriched posts were selected on the basis of the models' predictions (Section~\ref{sec:eval}), we also scored on the 200 randomly sampled posts alone: F1 was similar for GPT-5 Nano (0.690) and Llama 3.1-8B (0.544) and higher for Qwen 2.5-7B (0.530), whose recall fell most on the enriched posts (0.241).

Table~\ref{tab:links} locates these losses at the level of individual gold reactions. GPT-5 Nano identified 84.5\% of the 776 gold reactions, Llama 3.1-8B 78.9\% and Qwen 2.5-7B 59.7\%, but each coded only 71.2\%, 65.2\% and 52.5\% of the reactions it identified to the gold PT or an accepted equivalent. GPT-5 Nano and Llama 3.1-8B therefore lost more reactions at coding than by not identifying them, whereas for Qwen 2.5-7B missed reactions dominated, reflecting its upstream classification. Qwen 2.5-7B identified more than half of its reactions (53.6\%) only within rows that combined several reactions, against about a quarter for the other two models: the compound-concept failure seen in the mapping evaluation (Section~\ref{sec:errors}). Llama 3.1-8B produced the largest share of rows describing no qualifying reaction (16.7\%, against 9.4\% for GPT-5 Nano), which contributes to its lower precision. These shares are relative to each model's own output: Qwen 2.5-7B's figure (13.0\%) applies to fewer rows, because it extracted nothing from the 117 posts it did not classify as reporting a personal vaccine adverse event. The share of gold reactions identified and correctly coded (60.2\%, 51.4\% and 31.3\%) agrees with the recall in Table~\ref{tab:endtoend}, an independent check on the automatic scoring. Together, Llama 3.1-8B and Qwen 2.5-7B identified 84.4\% of the gold reactions, as many as GPT-5 Nano alone; all three models together identified 94.1\%, and only 16 reactions (2.1\%) were identified by Qwen 2.5-7B alone.

\section{Discussion}
This study presents a pipeline for extracting and mapping vaccine adverse event mentions from social media text to MedDRA, evaluated against a manually labelled stratified sample. The pipeline achieved 79.1\% strict and 89.4\% lenient accuracy overall, with lenient accuracy reflecting clinical usability for surveillance aggregation where an LLT resolving to a correct Preferred Term is sufficient. These figures compare favourably with the best-performing systems at the SMM4H 2024 shared task, where normalisation F1 scores ranged from 35.9\% to 53.6\% among LLM-based submissions \cite{li-etal-2024-srcb,berkowitz2024tlab}, though direct comparison is limited by differences in task design, gold standard construction, and evaluation metric.

The error analysis revealed that failures divided almost evenly between extraction and mapping stages, with compound concepts (multiple distinct symptoms merged into a single extracted reaction) being the single most frequent failure mode (n=17). This is notable because it is an upstream, correctable error: the mapping stage performed reliably (94.3\% lenient) when supplied with well-formed single-concept inputs, indicating that targeted prompt engineering to enforce reaction splitting would likely yield the largest single gain in end-to-end accuracy. The end-to-end evaluation supports this: Qwen 2.5-7B identified more than half of its reactions only within rows that combined several reactions. One likely contributor is the prompt itself: its only worked example illustrates splitting the same symptom across doses, whereas several distinct symptoms listed in one sentence (e.g.\ ``fever, chills and a sore arm'') are not illustrated, and its emphasis on recording each reaction once, as a complete verbatim phrase, may lead smaller models to keep such lists together. Adding a list-splitting example, tailoring the prompt to each model, or splitting multi-symptom reactions in a separate step before mapping are therefore promising next steps. The remaining mapping errors were predominantly right-concept/wrong-granularity mismatches (n=22), clinically equivalent errors that already count as correct under the lenient measure and are fit for PT-level surveillance aggregation.

The per-model comparison revealed a consistent hierarchy in how well each model's extractions could be mapped: strict mapping accuracy was 90.5\% on reactions extracted by GPT-5 Nano, 76.4\% for Llama 3.1-8B and 71.6\% for Qwen 2.5-7B. The end-to-end evaluation confirms this ordering on identical posts: of the reactions each model identified, GPT-5 Nano coded 71.2\% to the gold PT or an accepted equivalent, Llama 3.1-8B 65.2\% and Qwen 2.5-7B 52.5\% (Table~\ref{tab:links}). However, the gap between GPT-5 Nano and Llama 3.1-8B is modest, and Llama 3.1-8B extracted more reactions per post (mean 1.86 vs 1.77) and reached a broader concept vocabulary (566 vs 479 unique concepts) on the common-ground posts. For surveillance applications where sensitivity is paramount, this higher extraction yield combined with comparable normalisation performance makes Llama 3.1-8B an attractive choice. As an open-weight model deployable on local infrastructure, it also avoids the privacy, cost, and data-governance constraints associated with commercial API calls, which is a practical consideration for health data processing.

Qwen 2.5-7B, although its extractions were mapped less accurately, exhibited a qualitatively distinct extraction profile: it extracted 377 concepts found by neither of the other two models on the common-ground posts and shared only 33.4\% of its vocabulary with at least one other model. At the level of gold reactions in the end-to-end evaluation, however, this distinctness was mostly one of wording: only 16 of the 776 gold reactions were identified by Qwen 2.5-7B alone. The case for combining Llama 3.1-8B and Qwen 2.5-7B rests instead on coverage: together they identified as many gold reactions as GPT-5 Nano (84.4\% and 84.5\%), without requiring a commercial API. The fixed-logic normalisation stage accommodates such an ensemble naturally, processing spans from either model identically without retraining or recalibration. An ensemble would not by itself improve coding, however: all three models coded only 53--71\% of the reactions they identified to the gold PT, so the splitting of combined reactions and the choice of PT remain the main targets for improvement.

Several limitations constrain these conclusions. The per-model results of the mapping evaluation are based on unequal, partially overlapping subsets and should be interpreted as exploratory. The end-to-end evaluation provides a balanced comparison at the PT level; a balanced comparison at the LLT level, which requires expert judgement of each assigned LLT, remains future work. The end-to-end evaluation covers 380 Reddit posts, most concerning the shingles vaccine (304 of 380), so it does not support per-vaccine or per-platform comparisons. Because 180 of these posts were selected using the models' own outputs, results on the 200 randomly sampled posts are reported separately; and because gold annotation started from the models' candidate reactions, it may favour reactions the models found. The reaction-level links were made by a single annotator, and rows that combined qualifying and non-qualifying content were credited for the qualifying reactions they contained. The promising performance of Llama 3.1-8B as a locally deployable model also motivates future work on task-specific fine-tuning, which may narrow the remaining gap with GPT-5 Nano on normalisation accuracy while preserving the privacy and cost advantages of local deployment. Finally, the pipeline was evaluated on English-language posts from Reddit, Bluesky, YouTube, and X for three vaccine types; generalisation to other languages, platforms, or vaccine contexts remains to be established.

\section{Conclusion}
We presented a pipeline for extracting and normalising vaccine adverse event mentions from social media text and mapping them to MedDRA, combining LLM-based extraction with a fixed-logic layered mapping stage. Across three extraction models, the mapping evaluation found 79.1\% strict and 89.4\% lenient accuracy overall, and the end-to-end evaluation on 380 annotated Reddit posts found PT-level F1 between 0.43 and 0.67. While GPT-5 Nano's extractions were mapped most accurately, Llama 3.1-8B offered comparable performance with greater extraction breadth, and together with Qwen 2.5-7B it identified as many gold reactions as GPT-5 Nano, pointing toward an open-weight ensemble as a practical, privacy-preserving alternative to commercial APIs for surveillance deployment. 
\appendix
\section{Extraction Prompt}
\label{app:prompt}

\begin{promptbox}
\begin{PromptVerbatim}
You are an expert content classifier and medical NLP annotator.
Your task is to analyze the following input as a standalone social media
post and return structured data. Do not reply or summarise outside the
required structure.
Step 1: Adverse Event Classification

A "recent vaccine" refers to any vaccine, immunisation, or shot mentioned
as received in the past few years unless explicitly stated otherwise.
If there is NO explicit mention of a vaccine, immunisation,
vaccination, vaccine brand/name, or disease-based/general vaccine
type: classify as false.
Otherwise, determine if the post describes a physical or medical
reaction to a vaccine that was personally experienced by the author
or a clearly named close contact in the past few years. Accept
informal, telegraphic, or rhetorical styles if they clearly imply
recent, personal experience.
Exclude ambiguous cases, mentions of strangers/distant contacts,
news, or hypotheticals.
Step 2: Reaction Extraction
Only populate extracted_reactions if the classification is true.
If the classification is false, extracted_reactions MUST be an
empty list [] -- never include any objects. Make sure
is_personal_recent_vaccine_adverse_event and reasoning_summary
agree with each other.
EXTRACTION RULES:
Extract only information explicitly stated in the post.
REACTION keeps the author's own (lay) wording verbatim. The clean
clinical concept goes in the separate NORMALISED_REACTION /
SNOMED_DESCRIPTION fields -- do NOT clean up REACTION itself.
When to create a SEPARATE object: only for a genuinely DIFFERENT
symptom, OR the same symptom reported for a DIFFERENT dose.
When NOT to split: if ONE symptom from ONE dose changes over
time, record it ONCE and put the whole time course in TIMELINE.
REACTION must be the COMPLETE reaction phrase, keeping any named
body location inside REACTION (e.g. "sore arm", not "soreness").
Also record the location on its own in BODY_PART.
SEVERITY is intensity wording ONLY ("mild", "severe", "a bit").
It must NEVER contain duration or timing; such phrases belong in
TIMELINE.
DOSE is the dose identity only (e.g. "first dose"); timing words
belong in TIMELINE.
NORMALISED_REACTION: translate the lay/slang REACTION into a
clean, conventional clinical concept (e.g. "feel wrecked" ->
"fatigue", "arm is killing me" -> "arm pain"). A plain concept,
not a code or exact dictionary string, faithful to what was
described.
SNOMED_DESCRIPTION: best matching SNOMED CT description using
internal knowledge (e.g. "Pain in upper limb"). Fall back to the
NORMALISED_REACTION concept if not confident a real SNOMED term
applies.
If a field is not explicitly referenced, return "NOT_MENTIONED".
Do NOT infer, assume, or paraphrase.
WORKED EXAMPLE (same symptom across different doses):
Post: "My arm hurt bad for 3 days after the first Gardasil shot, about
a month after the second, and only a few days after the third."
CORRECT (one object per dose; durations go in TIMELINE; SEVERITY
stays NOT_MENTIONED as no intensity word is given):
{"VACCINE_TYPE":"Gardasil","DOSE":"first dose","REACTION":"arm
hurt","SEVERITY":"NOT_MENTIONED","TIMELINE":"3
days","BODY_PART":"arm","NORMALISED_REACTION":"arm
pain","SNOMED_DESCRIPTION":"Pain in upper limb"}
WRONG: "SEVERITY":"for 3 days" (duration, not intensity)

Respond with valid JSON only:

{
  "reasoning_summary": "<one sentence>",
  "is_personal_recent_vaccine_adverse_event": true or false,
  "extracted_reactions": []
}
\end{PromptVerbatim}
\end{promptbox}

\section*{Data Availability}
The post-level annotations of the Reddit subset and the pipeline serve as the data and baseline of Task~6 of the SMM4H-HeaRD 2027 shared task (\url{https://healthlanguageprocessing.org/smm4h-2027/}).
\bibliographystyle{ACM-Reference-Format}
\bibliography{custom}

\end{document}